\documentclass[11pt]{article}
\usepackage[margin=1in]{geometry}
\usepackage[T1]{fontenc}
\usepackage{lmodern}
\usepackage{amsthm,amsmath,amsfonts,amssymb,mathtools}
\usepackage[authoryear,round]{natbib}
\usepackage{bm,mathrsfs,booktabs,array,enumitem}
\usepackage[hidelinks]{hyperref}
\usepackage[capitalize,nameinlink,noabbrev]{cleveref}
\usepackage{microtype}
\numberwithin{equation}{section}
\allowdisplaybreaks
\theoremstyle{plain}
\newtheorem{mmgklresultcounterxxvi}{Theorem}
\newtheorem{mmgklpropositionbase}[mmgklresultcounterxxvi]{Proposition}
\newtheorem{mmgkllemmabase}[mmgklresultcounterxxvi]{Lemma}
\newtheorem{mmgklcorollarybase}[mmgklresultcounterxxvi]{Corollary}
\theoremstyle{definition}
\newtheorem{mmgklassumptionbase}[mmgklresultcounterxxvi]{Assumption}
\theoremstyle{definition}
\newtheorem{mmgkldefinitionbase}[mmgklresultcounterxxvi]{Definition}
\newtheorem{mmgklexamplebase}[mmgklresultcounterxxvi]{Example}
\theoremstyle{definition}
\newtheorem{mmgklremarkbase}[mmgklresultcounterxxvi]{Remark}
\newtheorem{mmgklopenproblembase}[mmgklresultcounterxxvi]{Open Problem}

\newenvironment{mmgkltheorem}[1][]{%
  \crefalias{mmgklresultcounterxxvi}{mmgkltheoremtype}%
  \begin{mmgklresultcounterxxvi}[#1]%
}{\end{mmgklresultcounterxxvi}}
\newenvironment{mmgklproposition}[1][]{%
  \crefalias{mmgklresultcounterxxvi}{mmgklpropositiontype}%
  \begin{mmgklpropositionbase}[#1]%
}{\end{mmgklpropositionbase}}

\newenvironment{mmgklcorollary}[1][]{%
  \crefalias{mmgklresultcounterxxvi}{mmgklcorollarytype}%
  \begin{mmgklcorollarybase}[#1]%
}{\end{mmgklcorollarybase}}

\newenvironment{mmgkldefinition}[1][]{%
  \crefalias{mmgklresultcounterxxvi}{mmgkldefinitiontype}%
  \begin{mmgkldefinitionbase}[#1]%
}{\end{mmgkldefinitionbase}}

\crefname{mmgklresultcounterxxvi}{theorem}{theorems}
\Crefname{mmgklresultcounterxxvi}{Theorem}{Theorems}
\crefname{mmgkltheoremtype}{theorem}{theorems}
\Crefname{mmgkltheoremtype}{Theorem}{Theorems}

\crefname{mmgklpropositiontype}{proposition}{propositions}
\Crefname{mmgklpropositiontype}{Proposition}{Propositions}
\crefname{mmgklpropositionbase}{proposition}{propositions}
\Crefname{mmgklpropositionbase}{Proposition}{Propositions}

\crefname{mmgkllemmatype}{lemma}{lemmas}
\Crefname{mmgkllemmatype}{Lemma}{Lemmas}
\crefname{mmgkllemmabase}{lemma}{lemmas}
\Crefname{mmgkllemmabase}{Lemma}{Lemmas}

\crefname{mmgklcorollarytype}{corollary}{corollaries}
\Crefname{mmgklcorollarytype}{Corollary}{Corollaries}
\crefname{mmgklcorollarybase}{corollary}{corollaries}
\Crefname{mmgklcorollarybase}{Corollary}{Corollaries}

\crefname{mmgklassumptiontype}{assumption}{assumptions}
\Crefname{mmgklassumptiontype}{Assumption}{Assumptions}
\crefname{mmgklassumptionbase}{assumption}{assumptions}
\Crefname{mmgklassumptionbase}{Assumption}{Assumptions}

\crefname{mmgkldefinitiontype}{definition}{definitions}
\Crefname{mmgkldefinitiontype}{Definition}{Definitions}
\crefname{mmgkldefinitionbase}{definition}{definitions}
\Crefname{mmgkldefinitionbase}{Definition}{Definitions}

\crefname{mmgklexampletype}{example}{examples}
\Crefname{mmgklexampletype}{Example}{Examples}
\crefname{mmgklexamplebase}{example}{examples}
\Crefname{mmgklexamplebase}{Example}{Examples}

\crefname{mmgklremarktype}{remark}{remarks}
\Crefname{mmgklremarktype}{Remark}{Remarks}
\crefname{mmgklremarkbase}{remark}{remarks}
\Crefname{mmgklremarkbase}{Remark}{Remarks}

\crefname{mmgklopenproblemtype}{open problem}{open problems}
\Crefname{mmgklopenproblemtype}{Open Problem}{Open Problems}
\crefname{mmgklopenproblembase}{open problem}{open problems}
\Crefname{mmgklopenproblembase}{Open Problem}{Open Problems}

\newcommand{\R}{\mathbb{R}}

\newcommand{\E}{\mathbb{E}}
\newcommand{\Prob}{\mathbb{P}}
\newcommand{\cX}{\mathcal{X}}
\newcommand{\cH}{\mathcal{H}}

\newcommand{\cB}{\mathcal{B}}
\newcommand{\cC}{\mathcal{C}}

\newcommand{\cF}{\mathcal{F}}

\newcommand{\cP}{\mathcal{P}}

\newcommand{\cT}{\mathcal{T}}

\newcommand{\sK}{\mathscr{K}}

\newcommand{\bx}{\bm{x}}
\newcommand{\by}{\bm{y}}

\newcommand{\dd}{\,\mathrm{d}}
\newcommand{\T}{\mathsf{T}}

\newcommand{\Span}{\operatorname{span}}

\newcommand{\tr}{\operatorname{tr}}

\newcommand{\dist}{\operatorname{dist}}

\newcommand{\argmin}{\operatorname*{arg\,min}}

\newcommand{\norm}[1]{\left\lVert #1\right\rVert}

\newcommand{\ip}[2]{\left\langle #1,#2\right\rangle}

\newcommand{\Sph}[1]{\mathbb{S}_{1}\!\left(#1\right)}
\newcommand{\Ball}[2]{\mathbb{B}_{#1}\!\left(#2\right)}

\newcommand{\Hcirc}{\mathcal{H}^{\circ}}

\hypersetup{pdftitle={Gaussian Kernel Ladders: Cumulative Depth, Adaptive Selection, and Finite Realization},
pdfauthor={Mahdi Mohammadigohari and Peijun Sang},
pdfsubject={Gaussian kernel ladders and representation selection}}

\title{Gaussian Kernel Ladders: Cumulative Depth, Adaptive Selection, and Finite Realization}
\author{Mahdi Mohammadigohari\\\small Independent Researcher, Bolzano, Italy\\\small\href{mailto:Mahdi.Mohammadigohari@gmail.com}{Mahdi.Mohammadigohari@gmail.com}
\and Peijun Sang\\\small Department of Statistics and Actuarial Science\\\small University of Waterloo\\\small\href{mailto:peijun.sang@uwaterloo.ca}{peijun.sang@uwaterloo.ca}}
\date{}
\begin{document}
\maketitle
\begin{abstract}
In nonlinear regression, learning a kernel can reduce the norm needed to represent a regression function. Prediction guarantees must then account for choosing both the kernel and predictor from the same observations.
We introduce Gaussian kernel ladders, which at each layer retain the preceding kernel and add a mixture of anchored Gaussian kernels applied to functions in its reproducing kernel Hilbert space (RKHS).
For fixed depth, norm radius, innovation strengths and positive bandwidth floors, we obtain an $n^{-1/2}$ Gaussian-complexity bound for the complete adaptive family, where $n$ is the sample size.
For bounded Lipschitz losses, we control the excess risk of approximate empirical minimizers relative to the best risk in this family. For bounded responses and squared loss, our bound for the clipped class separates squared approximation error, estimation error and the empirical optimization gap.
For a fixed kernel, conditional on any independent pilot used to select it, the expected squared risk of exact ridge regression converges to the best risk in the RKHS closure when the response has a finite second moment and the penalty $\rho_n>0$ satisfies $\rho_n\to0$ and $n\rho_n\to\infty$. With a suitable fixed first-layer mixture over dense linear directions, the limit is the Bayes risk whenever the input law gives no mass to the origin.
We also characterize when learners using finite mixtures can approach the best risk among predictors that vanish at the origin when it belongs to the domain. A single sequence of such learners with prescribed norm bounds $r_n$ achieves this limit in expectation for every law with a finite second moment of the response if and only if $r_n\to\infty$.
On a Boolean cube, three unit-mass Gaussian innovations represent sparse quadratic interactions exactly at a scale-normalized budget where ladders with at most two such innovations, a shallow Gaussian mixture of mass three and a specified exponential hierarchy incur positive approximation error. We give sample bounds for learning the unknown interaction.
\end{abstract}
\noindent\textbf{Keywords:} Gaussian kernel ladders; adaptive kernel learning; reproducing kernel Hilbert spaces; Gaussian complexity; constructive approximation.\\
\noindent\textbf{MSC 2020:} 62G08, 68Q32, 46E22.

\noindent\textbf{Preprint version.} This preprint contains the main article only. Supplementary sections and results identified by an S-prefix refer to the separate supplementary manuscript, which is not included in this preprint. That manuscript contains the complete proofs and additional implementation details.

\section{Introduction}
\label{sec:introduction}

A variable can carry no information about the conditional mean on its own and still be essential for prediction. For example, let $S=(S_1,\ldots,S_d)$ have independent uniform signs as coordinates. Suppose $Y=\theta A S_jS_k+\xi$, where $A>0$, $\theta\in\{-1,1\}$, $j\ne k$ and $\E(\xi\mid S)=0$. Then $\E(Y\mid S_i)=0$ for every $i$, yet the product $S_jS_k$ determines the regression function. When the pair is unknown, the statistician must learn which variables to combine as well as how to predict from them.

A kernel specifies which combinations of the inputs are easy to fit under a norm constraint. Two reproducing kernel Hilbert spaces (RKHSs) can both contain the true regression function and still incur different approximation errors at a given radius. This raises two questions. Can a kernel learned from the data represent the signal more accurately at a comparable budget? How much estimation error do we incur by learning the kernel and fitting the predictor on the same observations?

We introduce \emph{Gaussian kernel ladders} (GKLs). Starting with the linear kernel, each layer retains the current kernel and adds a mixture of Gaussian kernels. Each Gaussian compares two inputs through the values of a function $u$ in the current RKHS, at a bandwidth $\sigma$. We anchor the Gaussian at zero so that its features vanish when $u$ does. A probability measure on pairs $(u,\sigma)$ determines which coordinates enter the mixture and at what scales. We call each such addition an \emph{innovation}.

In the first innovation, $u$ is a linear projection. In the next, it can already combine a linear trend with a nonlinear function of another projection. The new Gaussian can act on that entire combination. A shallow Gaussian mixture applies every Gaussian directly to a linear projection, even if it uses many projections. The cumulative update also preserves every earlier predictor without increasing its RKHS norm. Thus a fit can retain a useful main effect while learning a nonlinear coordinate for an interaction.

\subsection{Contributions and statistical scope}

For the interaction example in the first paragraph, we compare predictors after giving each class a free intercept and normalizing kernel scale. Under the bandwidth conditions in \Cref{thm:sep-main}, three unit-mass innovations represent the signal exactly at a budget where every ladder with at most two unit-mass innovations has positive approximation error. The gap persists against a shallow Gaussian mixture with the same total mass of three and against the exponential hierarchy of \citet{huang2023}. For known $A$ and $|\xi|\le\nu<A$, an explicit selector recovers the pair and sign with a high probability. For any finite noise bound, we also control excess risk for selection over the finite target family. Once the excess-risk bound falls below a comparator's approximation floor, the representation advantage yields a prediction advantage. We also obtain a separation for a family of linked higher-order interactions.

For general prediction problems, we control selection over the full recursive family. At fixed depth, radius, innovation strengths and positive lower bounds on the bandwidths, its Gaussian complexity is $O(n^{-1/2})$. The layer measures and the predictor can all depend on the same $n$ observations. For bounded responses, our squared-loss bound separates approximation in the clipped class, estimation error and the error from approximate empirical minimization.

This bound also gives a comparison for an infinite-dimensional family of analytic regression functions on a cube. One Gaussian innovation suffices to represent every member at the specified radius. For input laws with a fixed positive uniform component, every ReLU neural Hilbert ladder (NHL) developed by \cite{chen2024} within the stated complexity budget incurs a positive approximation error, even with an arbitrary width and a finite depth. Approximate empirical minimization over the clipped GKL class achieves uniformly vanishing expected excess risk for the tolerance in Section~\ref{subsec:continuous-application}.

When the kernel is fixed independently of the fitting sample, we allow responses with a finite second moment. We identify the limiting risk of ridge regression when the penalty $\rho_n$ tends to zero and $n\rho_n\to\infty$. We also characterize the radii at which learners using finite mixtures can attain the optimal risk subject to anchoring. The Supplementary Material further quantifies how accurately finite networks can approximate individual ladder functions.

\subsection{Related work}
\label{sec:related-work}

\citet{huang2023} characterize scalar kernel recursions, their RKHS inclusions and strict Gaussian hierarchies. \citet{steinwart2016hierarchical} study finite hierarchical Gaussian models with statistical guarantees. Descriptions of Gaussian RKHSs and their bandwidth inclusions are well established \citep{steinwart2006,minh2010,steinwart2008,dette2021}, as are RKHS sums and embeddings \citep{aronszajn1950,berlinet2004}. GKL combines these ingredients through cumulative integral pullbacks indexed by the preceding RKHS.

Related function-space approaches include NHLs \citep{chen2024}, reproducing kernel chains \citep{heeringa2025}, and multilayer Banach and RKBS models \citep{e2020multilayerbanach,bartolucci2023rkbs,bartolucci2024deeprkbs}. NHL admits approximation by finite networks at every layer \citep[Theorem~9]{chen2024}. GKL combines contractive preservation of each realized RKHS with Gaussian-profile truncation. Section~S7 in the Supplementary Material compares the guarantees.

Learned Brownian projections provide a related approach to feature learning \citep{follain2025enhanced}. Brownian Kernel Ladders (BKL) recursively form integral RKHSs from Brownian pullbacks and use positive homogeneity to normalize support measures \citep{mohammadigohari2026bkl}. Variation Brownian Kernel Ladders (VBKL) construct a recursive dictionary of Brownian compositions and combine its elements through an outer signed measure \citep{mohammadigohari2026vbkl}. These Brownian constructions give depth-dependent H\"older estimates. On the standard basis sample $x_i=e_i\in\R^n$, the full adaptive BKL complexity has order $n^{-2^{-L}}$, so its sample-size exponent deteriorates with depth \citep[arXiv:2609.29525, Theorem~5.5]{mohammadigohari2026cove}. GKL uses Gaussian profiles, with support normalization carried through the bandwidth. For fixed depth, strengths and positive bandwidth floors, we obtain an $n^{-1/2}$ bound for the full adaptive family (\Cref{thm:full-adaptive-complexity}), with depth entering through the constant. Its cumulative update retains each preceding predictor without increasing its realized RKHS norm, allowing nonlinear features to be added while preserving the functions already available.

Kernel-matrix, kernel-function, hyperkernel and multiple-kernel learning already permit adaptive kernel choice \citep{lanckriet2004learningkernelmatrix,micchelli2005learningkernelfunction,ong2005learningkernelhyperkernels,sonnenburg2006largescalemultiple,rakotomamonjy2008simplemkl,gonen2011multiplekernellearning}. Existing capacity bounds include parameterized families and logarithmic dependence for fixed-kernel combinations \citep{srebro2006learningboundssupport,cortes2010generalizationboundslearning}. Deep kernel learning and compositional representer results address finite learned models and their regularization \citep{wilson2016,bohn2019representer,ji2024finitekernels,zhang2023dklbounds}. Our statistical bounds account for selection over the complete recursive family through explicit depth and bandwidth factors, alongside separate bounds for controlled dictionaries.

Misspecified kernel regression separates estimation error from approximation in an RKHS. In distribution regression, \citet[Theorem~7]{szabo2016distribution} obtain excess-risk bounds with an explicit approximation term and account for the additional sampling of the input distributions. In our independent-pilot result, the pilot determines the kernel before ridge regression is fitted on fresh observations. For finite Gaussian profiles, \citet[Corollary~4]{chamakh2020orlicz} give uniform random-feature approximation under an Orlicz condition on the spectral measure. We combine their approximation result with a ridge perturbation bound for fixed support functions. These companion results complement the full adaptive bound, which permits every layer to depend on the estimation sample.

\subsection{Organization}
\Cref{sec:construction} defines GKLs. \Cref{sec:full-adaptive} studies estimation with joint selection and ridge regression with an independently specified kernel. \Cref{sec:sep-comparison} compares approximation and prediction at stated budgets. \Cref{sec:simulation-studies} reports two simulation studies, and \Cref{sec:discussion} discusses the findings. The supplement contains the proofs and implementation details.

\section{Gaussian Kernel Ladders}
\label{sec:construction}

We first define a Gaussian kernel on the values of a single function. Averaging over functions and bandwidths gives the increment at each layer.

Throughout, $\cX\subset\R^d$ is compact and $V_{\cX}:=\Span(\cX)\ne\{0\}$. The first layer is the RKHS of the restricted linear kernel
\begin{equation*}
 k_1(x,x')=\ip{x}{x'},
\qquad
 \cH_1=\{x\mapsto\ip wx:w\in V_{\cX}\},\qquad
 \|x\mapsto\ip wx\|_{\cH_1}=\|w\|_2.
\end{equation*}
The nonzero-span assumption ensures that each layer has unit-norm support functions. For an RKHS $\cH$, write $\Sph{\cH}=\{u:\|u\|_{\cH}=1\}$ and $\Ball r\cH=\{f:\|f\|_{\cH}\le r\}$.

\subsection{Anchored Gaussian increments}
For bandwidth $\sigma>0$, let $\kappa_\sigma(s,t)=\exp\{-(s-t)^2/(2\sigma^2)\}$. Its anchored version is
\begin{equation}
 \overline\kappa_\sigma(s,t)
 =\kappa_\sigma(s,t)-\kappa_\sigma(s,0)-\kappa_\sigma(0,t)+1.
 \label{eq:anchored-gaussian}
\end{equation}
Its RKHS, denoted by $\Hcirc_\sigma$, consists of profiles vanishing at zero. Anchoring fixes a common origin for nonlinear features. The kernel has diagonal at most two and satisfies the scaling identity:
\begin{equation*}
 \overline\kappa_\sigma(cs,ct)=\overline\kappa_{\sigma/|c|}(s,t),\qquad c\ne0.
\end{equation*}

Let $\cH$ be an RKHS of continuous functions on $\cX$. For a Borel probability measure $\mu$ on $\Sph{\cH}\times(0,\infty)$, define
\begin{equation}
 q[\cH,\mu](x,x')
 :=\int \overline\kappa_\sigma(u(x),u(x'))\,\dd\mu(u,\sigma).
 \label{eq:integral-anchored-increment}
\end{equation}
This integral averages Gaussian kernels applied to values of the support functions $u$. The diagonal bound on $\bar{\kappa}_{\sigma}$ makes $q$ defined in \eqref{eq:integral-anchored-increment} a well-defined positive-semidefinite kernel. A \emph{bandwidth floor} is a fixed constant $\underline\sigma>0$ such that $\sigma\ge\underline\sigma$ for $\mu$-almost every $(u,\sigma)$. Existence of such a floor ensures that $q[\cH,\mu]$ is continuous on $\cX\times\cX$.

By the scaling identity above, dividing a nonzero support $u$ and its bandwidth $\sigma$ by $\|u\|_{\cH}$ preserves the pullback kernel.
Proposition~S2%
{} in the Supplementary  Material shows that this rescaling also preserves the mixture kernel for any finite positive Borel measure on such pairs.
A prescribed bandwidth floor $\underline\sigma$ is satisfied after rescaling exactly when
$\sigma/\|u\|_{\cH}\ge\underline\sigma$ almost everywhere with respect to the original measure.

\subsection{Realized and adaptive ladders}
Fix positive innovation strengths and bandwidth floors,
\begin{equation}
 (\lambda_\ell)_{\ell\ge1}\subset(0,\infty),\qquad
 (\underline\sigma_\ell)_{\ell\ge1}\subset(0,\infty).
 \label{eq:residual-strengths}
\end{equation}
A depth-$L$ ladder uses the first $L-1$ entries of these two sequences.

\begin{mmgkldefinition}[Realized Gaussian kernel ladder]
\label{def:realized-nested-gkl}
Start from the restricted linear kernel $k_1$. For $\ell \geq 1$, given $\cH_\ell=\cH_{k_\ell}$, choose a Borel probability measure
\[
 \mu_\ell\in\cP\bigl(\Sph{\cH_\ell}\times[\underline\sigma_\ell,\infty)\bigr),
 \qquad q_\ell=q[\cH_\ell,\mu_\ell],
\]
and set
\begin{equation*}
 k_{\ell+1}=k_\ell+\lambda_\ell q_\ell,\qquad
 \cH_{\ell+1}=\cH_{k_{\ell+1}}.
\end{equation*}
We call $(k_\ell,\cH_\ell)_{\ell=1}^L$ a realized ladder. Its measure sequence $\boldsymbol\mu=(\mu_1,\ldots,\mu_{L-1})$ is recursively admissible. Write $\mathfrak G_L$ for the set of these sequences.
\end{mmgkldefinition}

Cumulative addition preserves each preceding predictor with nonincreasing RKHS norm: $\cH_\ell\hookrightarrow\cH_{\ell+1}$ contractively. Sections~S1--S2 in the Supplementary Material give the sum-kernel identity and the regularity and strict-growth results.

\begin{mmgkldefinition}[Adaptive top-layer union and infimal complexity]
\label{def:adaptive-nested-gkl}
The adaptive top-layer union is defined as
\begin{equation*}
 \cH_L^{\mathrm G}:=\bigcup_{\boldsymbol\mu\in\mathfrak G_L}\cH_L^{\boldsymbol\mu},
\end{equation*}
where $\cH_L^{\boldsymbol\mu}$ is the realized top-layer RKHS with measure sequence $\boldsymbol{\mu}$. For $f\in\cH_L^{\mathrm G}$, define
\begin{equation}
 \begin{aligned}
 \widehat\cC_L^{\mathrm G}(f)
   &:=\inf_{\boldsymbol\mu:\,f\in\cH_L^{\boldsymbol\mu}}
       \|f\|_{\cH_L^{\boldsymbol\mu}},\\
 \cB_L^{\mathrm G}(r)
   &:=\{f\in\cH_L^{\mathrm G}:\widehat\cC_L^{\mathrm G}(f)\le r\}.
 \end{aligned}
 \label{eq:adaptive-infimal-complexity}
\end{equation}
\end{mmgkldefinition}

The infimal complexity is absolutely homogeneous. Each realized space carries its own Hilbert structure. Membership in $\cB_L^{\mathrm G}(r)$ does not require the infimum in \eqref{eq:adaptive-infimal-complexity} to be attained. For fixed depth $L$, radius $r$, innovation strengths $(\lambda_\ell)_{\ell\ge1}$ and positive bandwidth floors $(\underline\sigma_\ell)_{\ell\ge1}$, the closure of $\cB_L^{\mathrm G}(r)$ in $C(\cX)$ is compact by the uniform size and Lipschitz bounds.  %
See Theorem~S7 in the Supplementary Material for more detail.

On $[-a,a]$ with $a>0$, %
Proposition~S2.A in the Supplementary Material gives, for every $r>0$, a function in $\cB_3^{\mathrm G}(r)$ outside the uniform closure of $\cB_2^{\mathrm G}(r)$. The separation also holds at equal total innovation mass under a common bandwidth floor.

\section{Statistical guarantees}
\label{sec:full-adaptive}

In this section, we investigate the complexity of $\cB_L^{\mathrm G}(r)$ and its application in general empirical risk minimization and the kernel ridge regression. The basic setup is given as follows.
For Section~\ref{subsec:joint-selection}, fix depth $L\ge2$, radius $r>0$, the strengths $(\lambda_\ell)_{\ell\ge1}$, and positive bandwidth floors $(\underline\sigma_\ell)_{\ell\ge1}$ prior to observing the data. Take the candidate class to be $\cB_L^{\mathrm G}(r)$. Both the layer measures and the top-layer predictor may be selected from the estimation sample. Let $(\mathcal Y,\mathcal A)$ be a measurable space, $\nu_{XY}$ a probability measure on $\mathcal B(\cX)\otimes\mathcal A$, and $D_n=(X_i,Y_i)_{i=1}^n$ i.i.d. with this law. Write $\nu_X$ for the marginal law of $X$. For a jointly measurable loss $\ell:\R\times\mathcal Y\to[0,1]$ that is $L_\ell$-Lipschitz in its first argument, write the empirical risk and the population risk as
\begin{equation*}
 R_n(f)=\frac1n\sum_{i=1}^n\ell(f(X_i),Y_i),\qquad\text{and}\qquad
 R(f)=\E\ell(f(X),Y),
\end{equation*}
respectively.

By a learned representation we mean the sequence of layer measures that determines the GKL kernel. Section~\ref{subsec:joint-selection} investigates the estimation error when we choose this representation and the predictor on the same sample. Section~\ref{subsec:misspec-ridge} treats ridge regression when the kernel is fixed independently of the fitting sample.

\subsection{Learning over the full adaptive family}
\label{subsec:joint-selection}

In empirical risk minimization, the Gaussian complexity of the loss class quantifies the richness of the hypothesis class and yields data-dependent generalization bounds on the excess risk \citep{bartlett2002}.
For a fixed sample $\bx=(x_1,\ldots,x_n)$ and independent standard Gaussian variables $\gamma_i$, define
\begin{equation*}
 \widehat{\mathfrak G}_{\bx}(\cF)
 :=\E_\gamma\left\{\sup_{f\in\cF}\frac1n\sum_{i=1}^n\gamma_i f(x_i)\right\}.
\end{equation*}
We abbreviate this quantity as $\widehat{\mathfrak G}_n$ when the sample is understood. For a deterministic class evaluated on random inputs, the population Gaussian complexity is $\mathfrak G_n(\cF)=\E_{X_{1:n}}\widehat{\mathfrak G}_{X_{1:n}}(\cF)$. This quantity measures how strongly functions in the class can correlate with Gaussian weights on the sample.

\begin{mmgkltheorem}[Full adaptive Gaussian complexity]
\label{thm:full-adaptive-complexity}
For every $L\ge2$, $r>0$ and sample $\bx\in\cX^n$,
\begin{equation}
 \widehat{\mathfrak G}_{\bx}(\cB_L^{\mathrm G}(r))
 \le \frac{rC_L}{n}\left(\sum_{i=1}^n\|x_i\|_2^2\right)^{1/2},
 \qquad\text{where}~~C_L=\prod_{\ell=1}^{L-1}\left(1+\frac{8\lambda_\ell}{\underline\sigma_\ell^2}\right)^{1/2}.
 \label{eq:main-full-complexity}
\end{equation}
In particular, if $R_X:=\sup_{x\in\cX}\|x\|_2$, the bound is at most $rC_LR_X/\sqrt n$. For i.i.d. inputs, the population Gaussian complexity of the class is at most $rC_L(\E\|X\|_2^2/n)^{1/2}$.
\end{mmgkltheorem}

The upper bound on the data-dependent Gaussian complexity accounts for selection at every layer. The factor $C_L$ makes the dependence on depth, strengths and bandwidth floors explicit. The proof uses the Fourier features of the anchored Gaussian and iterates a contraction bound through the cumulative updates.  Section~S4 in the Supplementary Material gives the detailed proof and a sharper form.

Exact empirical minimization can be computationally demanding \citep{chandrasekaran2013}. We therefore allow an optimization tolerance $\eta\ge0$. An $\eta$-approximate empirical minimizer has training loss at most $\eta$ above the infimum over the candidate class. A positive tolerance accommodates an inexact solver, even when the infimum is not attained. For example, multiple-kernel SVM classification and regression use primal--dual gaps to control numerical accuracy of their regularized objectives \citep{rakotomamonjy2008simplemkl}. Here $\eta$ bounds the unregularized empirical risk gap over the stated class. The following corollary separates this optimization error from the statistical error. Setting $\eta=0$ gives exact empirical minimization when a minimizer exists.

\begin{mmgklcorollary}[Full adaptive generalization and excess risk]
\label{cor:full-adaptive-generalization}

There is a universal constant $C>0$ such that the following statements hold, each with probability at least $1-\delta$ for any $\delta \in (0, 1)$.
\begin{enumerate}[label=(\roman*)]
\item For a loss satisfying the learning setup,
\begin{equation*}
 \sup_{f\in\cB_L^{\mathrm G}(r)}|R(f)-R_n(f)|
 \le C L_\ell\frac{rC_L}{n}\left(\sum_{i=1}^n\|X_i\|_2^2\right)^{1/2}
 +3\sqrt{\frac{\log(4/\delta)}{2n}}.
\end{equation*}
On this event, every measurable $\widehat f_r\in\cB_L^{\mathrm G}(r)$ satisfying $R_n(\widehat f_r)\le\inf_{f\in\cB_L^{\mathrm G}(r)}R_n(f)+\eta$ for some $\eta\ge0$ obeys
\begin{equation*}
 R(\widehat f_r)-\inf_{f\in\cB_L^{\mathrm G}(r)}R(f)
 \le2\sup_{f\in\cB_L^{\mathrm G}(r)}|R(f)-R_n(f)|+\eta.
\end{equation*}
\item Suppose $Y\in\R$ and $|Y|\le B$ almost surely for some $B>0$. Put $m(x)=\E(Y\mid X=x)$ and
\[
 \cF_{L,r,B}:=\{\operatorname{clip}_B(f):f\in\cB_L^{\mathrm G}(r)\},
 \qquad\text{where}~~ \operatorname{clip}_B(u)=\max\{-B,\min\{B,u\}\}.
\]
If a measurable $\widehat g\in\cF_{L,r,B}$ satisfies, for some $\eta\ge0$,
\[
 \frac1n\sum_{i=1}^n\bigl\{\widehat g(X_i)-Y_i\bigr\}^2
 \le \inf_{g\in\cF_{L,r,B}}\frac1n\sum_{i=1}^n\bigl\{g(X_i)-Y_i\bigr\}^2+\eta,
\]
then
\begin{equation*}
 \begin{aligned}
 \|\widehat g-m\|_{L^2(\nu_X)}^2
 &\le \inf_{g\in\cF_{L,r,B}}\|g-m\|_{L^2(\nu_X)}^2
 +CB\frac{rC_L}{n}\left(\sum_{i=1}^n\|X_i\|_2^2\right)^{1/2}\\
 &\quad+CB^2\sqrt{\frac{\log(4/\delta)}{n}}+\eta.
 \end{aligned}
\end{equation*}
\end{enumerate}
\end{mmgklcorollary}

In both parts of \Cref{cor:full-adaptive-generalization}, the same observations may be used to select the layer measures $\boldsymbol\mu=(\mu_1,\ldots,\mu_{L-1})$ and the final predictor. Each $\mu_\ell$ is a probability measure on pairs $(u,\sigma)$ that consist of a unit-norm function in the current RKHS and an admissible bandwidth. In part~(ii), we evaluate squared loss after clipping the predictor.

The left side of the bound in part~(ii), i.e., $ \|\widehat g-m\|_{L^2(\nu_X)}^2$, is the excess squared risk over the Bayes risk. The first term on the right is the best squared approximation error in the clipped class. The next two terms control estimation error uniformly over this class, and $\eta$ bounds the empirical optimization gap in units of average squared loss. Section~S4 in the Supplementary Material gives the detailed proof.

A sample-specific refinement for these upper bounds uses a single matrix dominating every admissible Gram matrix. Let $\sK_L^{\mathrm G}(\bx)$ be the closure of $\{[k_L^{\boldsymbol\mu}(X_i,X_j)]_{i,j}:\boldsymbol\mu\in\mathfrak G_L\}$, where $k_L^{\boldsymbol{\mu}}$ denotes the reproducing kernel of $\cH_L^{\boldsymbol\mu}$, and define
\begin{equation*}
 \tau_L^{\mathrm G}(\bx)=\min\{\tr N:N\succeq K\text{ for every }K\in\sK_L^{\mathrm G}(\bx)\}.
\end{equation*}
For a given sample $\bx=(X_1,\ldots,X_n)$, the factor $C_L(\sum_i\|X_i\|_2^2)^{1/2}$ in \eqref{eq:main-full-complexity} and in both parts of \Cref{cor:full-adaptive-generalization} can be replaced by the smaller of this factor and $\sqrt{\tau_L^{\mathrm G}(\bx)}$. The minimum defining $\tau_L^{\mathrm G}(\bx)$ is attainable, and $\tau_L^{\mathrm G}(\bx)$ depends continuously on the sample. Section~S4 in the Supplementary Material gives the full statements and proofs.

For a fixed kernel, approximation is limited to a single RKHS. In \Cref{cor:full-adaptive-generalization}(ii), the infimum ranges over the clipped adaptive radius class. At fixed confidence, depth, radius, strengths, bandwidth floors and response bound, the estimation term is $O(n^{-1/2})$ on the compact input domain.

The cumulative update allows a predictor to retain a linear effect while adding nonlinear features. Section~\ref{sec:sep-comparison} addresses the questions when this flexibility can sufficiently reduce the approximation error and consequently improve prediction. %Its two examples use different budgets and different estimation results.

\citet{chen2024} introduced neural Hilbert ladders (NHLs) to describe the functions represented by multilayer neural networks without fixing their widths, and to connect representation cost with approximation, generalization and feature learning. Starting from a linear RKHS, each next kernel averages products of a fixed activation applied to functions from the preceding RKHS. ReLU ladders use $\varphi(t)=\max\{t,0\}$ as the activation function. Varying the layer measures gives a union of RKHSs, so the feature representation can be learned along with the output function. GKL also builds kernels recursively. Each step adds a Gaussian pullback mixture with selectable bandwidths to the preceding kernel.

On a unit input ball, ReLU NHLs admit full-family bounds with sample-size exponent $n^{-1/2}$ and a depth factor of order $\sqrt L$ under Chen's complexity normalization \citep[Theorem~10]{chen2024}. For GKL the depth dependence enters through $C_L$, and a sample-dependent covariance bound can sharpen the estimate. Each bound quantifies estimation error over a different norm ball. Section~S7 in the Supplementary Material compares the constructions and normalizations, and Section~S9 gives a fully finite approximation with an explicit count of all network parameters.
Theorem~S7.A in the Supplementary Material compares GKL directly with ReLU NHLs. On a fixed oscillatory design, one Gaussian innovation attains zero approximation error, whereas every ReLU NHL within the declared complexity budget has squared error at least $1/4$, with no restriction on width or depth. The input contains a constant coordinate, and the comparator also receives a free output intercept and clipping. GKL's bandwidth cost is charged through its full complexity coefficient. \Cref{cor:full-adaptive-generalization} gives a prediction advantage once the estimation and empirical optimization terms fall below this gap. Section~\ref{subsec:continuous-application} extends the continuous-input comparison to an infinite-dimensional analytic family, with several varying covariates and a class of input laws.

Other deep-kernel approaches address related questions. \citet{huang2023} study scalar compositions of kernels and the resulting RKHS inclusions. \citet{steinwart2016hierarchical} establish universality and SVM consistency for hierarchical Gaussian kernels. \citet{bohn2019representer} derive representer theorems for compositions of RKHS functions, while \citet{heeringa2025} develop reproducing kernel chains with finite-network solutions to their regularized empirical-risk problems. These results explain expressivity, consistency or finite representations in their respective models. \Cref{cor:full-adaptive-generalization} bounds estimation error when the cumulative Gaussian representation and predictor are selected from the same sample.

\subsection{Ridge regression with a fixed or independently selected kernel}
\label{subsec:misspec-ridge}

We now consider squared loss with $\E Y^2<\infty$. Let $K$ be a continuous realized depth-$L$ GKL kernel, fixed or selected by an independent pilot, and let $m(x)=\E(Y\mid X=x)$ and $v=\E\{Y-m(X)\}^2$. Assume that any pilot-selected kernel is jointly measurable. Conditional on the pilot, fix $\rho>0$ and fit fresh iid observations by
\[
 \widehat f_\rho
 =\argmin_{f\in\cH_K}
 \left\{\frac1n\sum_{i=1}^n(Y_i-f(X_i))^2+\rho\|f\|_{\cH_K}^2\right\},
\]
where $\cH_K$ denotes the RKHS generated by $K$.
By the representer theorem \citep{wahba1990spline}, $\widehat f_\rho(x)=\sum_{i=1}^n c_i K(X_i,x)$. With $\by=(Y_1,\ldots,Y_n)^\top$ and $G_{ij}=K(X_i,X_j)$, one choice is $c=(G+n\rho I_n)^{-1}\by$, valid even for singular $G$.
Define
\[
 A_K(\rho):=\inf_{g\in\cH_K}
 \{\|g-m\|_{L^2(\nu_X)}^2+\rho\|g\|_{\cH_K}^2\}~~\text{and}~~
 \kappa_L^2:=R_X^2+2\sum_{\ell=1}^{L-1}\lambda_\ell.
\]

\begin{mmgkltheorem}[Ridge risk without an RKHS membership assumption]
\label{thm:misspec-ridge}
Under the preceding assumptions, both statements below concern the expectation over the fitting sample, conditional on the pilot when present.
\begin{enumerate}[label=(\roman*),beginpenalty=10000]
\item For $t=\kappa_L^2/(n\rho)$, we have
\begin{equation*}
 \E\|\widehat f_\rho-m\|_{L^2(\nu_X)}^2
 \le(1+t)^2A_K(\rho)+(2t+t^2)v.
\end{equation*}
\item Keep the realized kernel fixed as $n$ increases. If the positive penalties satisfy $\rho = \rho_n\to0$ and $n\rho_n\to\infty$, then
\begin{equation*}
 \E\|\widehat f_{\rho_n}-m\|_{L^2(\nu_X)}^2
 \longrightarrow
 \dist_{L^2(\nu_X)}\!\left(m,\overline{\cH_K}^{\,L^2(\nu_X)}\right)^2.
\end{equation*}
\end{enumerate}
\end{mmgkltheorem}
Here $\overline{\cH_K}^{\,L^2(\nu_X)}$ is the set of limits in mean square of functions in $\cH_K$, and
\[
 \dist_{L^2(\nu_X)}\!\left(m,\overline{\cH_K}^{\,L^2(\nu_X)}\right)^2
 =\inf_{g\in\cH_K}\int_\cX |m(x)-g(x)|^2\,\dd\nu_X(x).
\]
This is the infimum of the squared approximation errors over the RKHS. It is zero whenever $m$ can be approximated arbitrarily well in the mean square, even when $m$ itself is outside $\cH_K$.

The diagonal bound $K(x,x)\le\kappa_L^2$ follows from the anchored Gaussian construction. Theorem \ref{thm:misspec-ridge} imposes no further spectral or RKHS membership condition. If $m\in\cH_K$, then $A_K(\rho)\le\rho\|m\|_{\cH_K}^2$; if $m$ is only in its $L^2$-closure, \Cref{thm:misspec-ridge}(ii) still gives Bayes consistency. Section~S3 in the Supplementary Material proves the result by leave-one-out identities and gives an explicit example with $m(x)=|x|$ outside the RKHS. Section~S5 bounds the additional risk from approximating fixed Gaussian profiles by random features. Here the ridge fit uses fresh data and a kernel fixed in advance or selected by an independent pilot.

Choose a dense sequence $(a_j)_{j\ge1}$ in the unit sphere of
$V_{\cX}$, put $u_j(x)=\langle a_j,x\rangle$, and fix one finite
$\sigma_\star\ge\underline\sigma_1$. The first-layer probability
\[
 \mu_1^\star=\sum_{j=1}^{\infty}2^{-j}\delta_{(u_j,\sigma_\star)}
\]
is admissible.

For a realized ladder with first measure $\mu_1^\star$ and top kernel $K$, Section~S3 shows that the uniform closure of $\cH_K$
is $\{h\in C(\cX):h(0)=0\}$ when $0\in\cX$, and $C(\cX)$
otherwise. It also characterizes the $L^2$ closure. This indicates which misspecified targets can be approximated arbitrarily
closely. A uniform norm bound for prescribed accuracy, a convergence rate,
or a comparison of depths at fixed norm would require additional estimates.

The same section allows jointly measurable kernels selected by growing
independent pilots, at fixed depth, strengths and floors, when their first
measure retains a fixed share $\varepsilon\mu_1^\star$, with
$0<\varepsilon<1$. A common RKHS approximation bound then gives
the limits stated in \Cref{cor:rich-gkl-ridge-main} in terms of expectation over both pilot and training data.
The fixed-share condition is an additional requirement on the learned
kernel. Extending the conclusion to unrestricted kernel selection or to a
fixed finite-feature approximation would require a separate consistency argument.

For the fixed mixture $\mu_1^\star$, the following corollary states the resulting risk limits. The realized kernel, including the mixture of directions and bandwidths, stays fixed as the fitting sample grows. The regularization varies as specified below.

\begin{mmgklcorollary}[A construction attaining Bayes risk]
\label{cor:rich-gkl-ridge-main}
Fix $L\ge2$ and a realized ladder whose first measure is
$\mu_1^\star$; later measures may be any admissible choices. Keep
$K=k_L$ fixed as the training sample size grows. Suppose the observations
are iid, $\E Y^2<\infty$, and the deterministic positive sequence $\rho_n$
satisfies $\rho_n\to0$ and $n\rho_n\to\infty$.
Write $R(f)=\E\{Y-f(X)\}^2$ and $R^*=\E\{Y-m(X)\}^2$.
\begin{enumerate}[label=(\roman*)]
\item If $\Prob(X=0)=0$, exact ridge regression in $\cH_K$ satisfies
\[
 \E_{D_n}R(\widehat f_{\rho_n})-R^*
 =\E_{D_n}\|\widehat f_{\rho_n}-m\|_{L^2(\nu_X)}^2
 \longrightarrow0.
\]
If instead $p:=\Prob(X=0)>0$, this limit is $p|m(0)|^2$,
where $m(0)=p^{-1}\E[Y\mathbf1_{\{X=0\}}]$.
\item For the explicitly augmented kernel $K^+=K+c$, $c>0$,
the kernel ridge regression in $\cH_{K^+}$ has expected excess squared risk converging to zero for every Borel input law on $\cX$.
The constant component is penalized in the RKHS norm, and
\Cref{thm:misspec-ridge}(i) applies with
$t=(\kappa_L^2+c)/(n\rho)$.
\end{enumerate}
\end{mmgklcorollary}

In \Cref{cor:rich-gkl-ridge-main} (i), the first-layer measure stays fixed and has at most countably many atoms. We now ask which deterministic radius sequences permit a learner to attain the same limiting excess risk with only finitely many atoms per layer at each sample size.

\begin{mmgkltheorem}[Consistency at prescribed radii]
\label{thm:finite-radius-consistency}
Fix the compact domain $\cX$ with $V_{\cX}\ne\{0\}$, the depth $L\ge2$,
and the positive strengths and bandwidth floors of
\eqref{eq:residual-strengths}. Let $(r_n)_{n\ge1}$ be any deterministic
sequence of finite nonnegative radii. The condition $r_n\to\infty$
is necessary and sufficient for the existence of a sequence of
measurable learning rules satisfying both (i) and (ii).
\begin{enumerate}[label=(\roman*)]
\item For every sample of size $n$, the rule returns
$\widehat f_n\in\cB_L^{\mathrm G}(r_n)$ using a ladder with finitely
supported measures and a finite sum of kernel sections as readout.
\item For every law $P$ on $\cX\times\R$ with $\E_P Y^2<\infty$,
let $D_n\sim P^{\otimes n}$, $m(x)=\E_P[Y\mid X=x]$ and
$p=P(X=0)$. The rule's expected excess squared risk satisfies
\[
 \lim_{n\to\infty}\E_{D_n}\|\widehat f_n-m\|_{L^2(P_X)}^2
 =
 \begin{cases}
  0, & p=0,\\
  p|m(0)|^2, & p>0 .
 \end{cases}
\]
\end{enumerate}
\end{mmgkltheorem}

The necessity statement covers every learning rule with the stated output constraint. For sufficiency, Theorem~S3.A in Section~S3.4 of the Supplementary Material constructs a deterministic kernel $K_n$ from finite mixtures before observing the sample. If $r_n=0$, the rule returns zero. Otherwise it sets $\rho_n=\max\{n^{-1/2},1/r_n\}$ and returns the exact ridge fit in $\cH_{K_n}$ when $n^{-1}\sum_iY_i^2\le\rho_n r_n^2$, and zero otherwise. Comparison with the zero predictor in the ridge objective ensures the radius bound on every sample. When $r_n\to\infty$, we have $\rho_n\to0$ and $n\rho_n\ge\sqrt n$. Since $K_n$ can change with $n$, the proof applies \Cref{thm:misspec-ridge}(i) separately at each sample size.

The same sequence of rules works for all laws in part~(ii). The fitted norms may stay bounded even as the allowed radii diverge. For approximate empirical minimization of unmodified squared loss over the full adaptive class, Theorem~S4.A in the Supplementary Material gives separate sufficient conditions, namely $r_n\to\infty$, $r_n^2/\sqrt n\to0$ and a vanishing expected empirical optimization gap.

\section{Theoretical comparisons}
\label{sec:sep-comparison}

In this section, we give two examples in which approximation differs at stated budgets for our GKL class and some other comparator classes. In each example we ask whether the reduction in approximation error is large enough to offset the estimation error established in Section \ref{sec:full-adaptive}.

The first example, in Sections~\ref{subsec:sep-classes}--\ref{subsec:sep-statistical}, concerns sparse interactions on a Boolean cube. It uses a scale-invariant budget with a free intercept and a separate analysis of selection over a finite target family.
We consider regression in which the signal depends on a small collection of unknown variables or interactions. Multi-index regression, for example, estimates a small set of relevant projections together with the response function \citep{follain2025enhanced}. We begin with an unknown pairwise interaction. As in the introductory example, the inputs $S_1,\ldots,S_d$ are independent uniform signs and $Y=\theta A S_jS_k+\xi$, where $A>0$ is fixed, the distinct indices $j,k$ and sign $\theta\in\{-1,1\}$ are unknown, and $\E(\xi\mid S)=0$. Every marginal regression satisfies $\E(Y\mid S_i)=0$, although the product $S_jS_k$ determines the signal. The learning task is to identify the interacting pair and predict its joint effect, which is invisible in the individual conditional means. We then extend the comparison to three unknown block parities, whose linked interactions can involve arbitrarily many coordinates.

For norm-constrained kernel regression, the question is how much norm a given representation requires. We compare a GKL that uses three unit-mass Gaussian innovations with three classes: GKLs with at most two such innovations, a shallow Gaussian mixture with the same total innovation mass of three, and the hierarchical exponential kernels of \citet{huang2023}, with their scale and depth allowed to vary as specified below. In each class, the approximation error is an infimum over all admissible kernels and predictors.

Centering removes the constant component, and scale normalization makes the budgets invariant to rescaling the kernel. Under the stated bandwidth conditions, \Cref{thm:sep-main} gives a common normalized norm budget at which the three-innovation GKL represents either type of interaction exactly but each comparator class has a positive approximation error. Proposition~\ref{prop:sep-statistical} gives a recovery guarantee when the noise bound is smaller than the signal amplitude, and a finite-class risk bound for every finite noise bound. These guarantees yield a prediction advantage when their excess-risk bounds fall below the comparator floors.

The second example, in Section~\ref{subsec:continuous-application}, concerns analytic regression functions on a continuous domain. We use the original adaptive radius and apply the clipped squared-loss bound in \Cref{cor:full-adaptive-generalization}(ii) directly.

\subsection{Comparison classes and normalization}
\label{subsec:sep-classes}

For $d\ge2$, let $P_d$ be uniform on $\cX_d=\{-d^{-1/2},d^{-1/2}\}^d$, and write $S=\sqrt dX$. For $A>0$, set
\begin{equation}
 \cT_d(A)=\{f_{\theta,jk}(x)=\theta A d x_jx_k:
 \theta\in\{-1,1\},\ 1\le j<k\le d\}.
 \label{eq:sep-targets}
\end{equation}
These smooth quadratic targets depend on two unknown coordinates. For $d\ge6$, let $U_1,U_2,U_3\subseteq\{1,\ldots,d\}$ be pairwise disjoint unknown blocks, with $|U_a|\ge2$, and put $P_a(S)=\prod_{i\in U_a}S_i$. Define
\begin{equation}
 T_U(S)=1-\frac{\{1-P_1(S)\}\{1-P_2(S)\}\{1-P_3(S)\}}{4},
 \qquad f_{\theta,U}(X)=\theta A T_U(S).
 \label{eq:sep-block-targets}
\end{equation}
Let $\mathcal F_d(A)$ consist of all these targets with both signs, and set $\mathcal F_d(A)=\varnothing$ for $d<6$ and $\mathcal U_d(A)=\cT_d(A)\cup\mathcal F_d(A)$. The expansion of $T_U$ has constant term $3/4$ and seven nonconstant parity terms: coefficient $1/4$ on each $P_a$ and on $P_1P_2P_3$, and $-1/4$ on each $P_aP_b$. The blocks may have unequal or odd sizes. Thus the extension permits arbitrarily high interaction order, with these coefficients linked as in \eqref{eq:sep-block-targets}. Define
\begin{align*}
 V_d(k)&=\E k(X,X)-\E k(X,X'),\\
 J_{d,k}(f)&=\sqrt{V_d(k)}\inf_{f=b+h}\norm h_{\cH_k},
 \qquad b\in\R,\ h\in\cH_k,
\end{align*}
where $X,X'$ are independent, $V_d(k)>0$, and an empty infimum is infinite. For $c>0$, the identities $V_d(ck)=cV_d(k)$ and $\norm h_{\cH_{ck}}^2=c^{-1}\norm h_{\cH_k}^2$ give $J_{d,ck}(f)=J_{d,k}(f)$, so the budget $J_{d,k}$ is unchanged by positive kernel scaling.
The quantity $J_{d,k}(f)$ is the minimum coefficient norm for representing $f$ with a free intercept after centering the feature map and rescaling it to have mean squared norm one.
All comparison classes receive a free intercept and use the scale-invariant budget $J_{d,k}$. This normalization differs from the adaptive complexity $\widehat\cC_L^{\mathrm G}$.

Write $k^{(0)}(x,x')=\ip{x}{x'}$ and
\begin{equation*}
 k^{(\ell)}=k^{(\ell-1)}+
 \int\overline\kappa_\sigma(t(\cdot),t(\cdot))\,
 \dd\mu_\ell(t,\sigma),\qquad \ell=1,\ldots,D,
\end{equation*}
where $\mu_\ell$ is a probability measure, $\norm t_{\cH_{k^{(\ell-1)}}}=1$, and $\overline\kappa_\sigma$ is the anchored Gaussian in \eqref{eq:anchored-gaussian}. Bandwidths belong to specified sets $\Sigma_\ell\subset(0,\infty)$; these may be intervals with positive floors or finite sets. Let $\mathscr G_{d,D}(B)$ be the union of $\{f:J_{d,k^{(D)}}(f)\le B\}$ over these ladders. Each innovation has mass one. Here $D$ counts Gaussian innovations, so $D=3$ corresponds to the depth $L=4$. Width is unrestricted in the lower bounds. The pair construction uses one atom per layer; the block construction uses eight, one and one atoms, respectively.

We call a Gaussian mixture \emph{shallow} if every Gaussian acts directly on a linear projection of the input. No component uses a nonlinear coordinate learned by another component.
For comparison at equal total innovation mass, let $\mathscr S_{d,\tau}(B)$ be the analogous radius-$B$ class generated by the shallow kernel
\begin{equation*}
 k^{\mathrm{sh}}(x,x')=\ip{x}{x'}+
 \tau\int\overline\kappa_\sigma(\ip wx,\ip w{x'})\,
 \dd\mu(w,\sigma),\qquad \tau>0,
\end{equation*}
with arbitrary linear directions, positive bandwidths and probability measures. We set $\tau=3$ to match the total mass of three unit-mass innovations. The shallow class allows unrestricted direction norms and all positive bandwidths.

The hierarchical exponential kernels are defined as
\begin{align*}
 H_{0,\gamma}(x,x')&=e^{-\gamma\norm{x-x'}_1},\qquad \gamma>0,
 \\
 a_0&=0,\quad a_\ell=e^{a_{\ell-1}},\quad
 H_{\ell,\gamma}=\exp\{a_\ell(H_{\ell-1,\gamma}-1)\}.
\end{align*}
This structure was proposed in \citet{huang2023}, whose coefficient $e_{\ell-1}(1)$ equals $a_\ell$. We use HLZ, from Huang--Lu--Zhang, as shorthand for this exponential hierarchy. For an integer $L_H\ge0$, let $\mathscr E_{d,L_H}(B)$ be the union of the affine radius-$B$ classes over every $\gamma>0$ and $0\le\ell\le L_H$. The comparator may use unrestricted computational resources to select its bandwidth and depth. Learning rules observe input--response pairs. The approximation lower bounds hold even if the kernel and predictor are chosen with knowledge of the target. On $\cX_d$, HLZ's isotropic Gaussian-based hierarchy \citep[equation~(59)]{huang2023} gives the same comparator class after rescaling its positive scale parameter; Section~S6 in the Supplementary  Material gives the identity.

\subsection{Separation at a common norm budget}
\label{subsec:sep-approximation}

The following theorem presents the comparison of the aforementioned function class in terms of the approximation error given a common budget, i.e., $J_{d,k}(f) \leq B$ for some fixed $B$.
For a fixed target $f_*$, we take the infimum of $\|f-f_*\|_{L^2(P_d)}^2$ over all admissible kernels $k$ and predictors $f$ in each class with $J_{d,k}(f)\le B$. Here $B=\sqrt2 A$ for every class.
\begin{mmgkltheorem}[Depth and comparator separation]
\label{thm:sep-main}
Fix $d\ge2$, $A>0$, $L_H\ge0$ and $B=\sqrt2 A$. Write $\lambda_0=(3+e^{-8}-4e^{-2})/8$ and $\beta_0=(1-e^{-8})/2$.
\begin{enumerate}[label=(\roman*)]
\item For every $f_*\in\cT_d(A)$, if three successive admissible bandwidths satisfy
\begin{equation}
 \sigma_1\le\frac1{\sqrt{2d}},\qquad
 \sigma_2\le\frac{\sqrt{\lambda_0}}2,\qquad
 \sigma_3\le\frac{\sqrt{\lambda_0+\beta_0}}2,
 \label{eq:sep-floor}
\end{equation}
a three-innovation ladder represents $f_*$ exactly at radius $B$. At this radius, the squared $L^2(P_d)$ errors of every ladder with at most two unit-mass innovations, every shallow kernel of total mass three, and every exponential comparator are respectively at least
\begin{equation*}
 A^2(1-\sqrt{14/17})^2,\qquad
 A^2(1-\sqrt{18/23})^2,\qquad
 A^2(1-\sqrt{2/3})^2.
\end{equation*}
\item For every $f_*\in\mathcal F_d(A)$, let $R=|U_1|+|U_2|+|U_3|$. If the admissible bandwidths satisfy
\begin{equation}
 \sigma_1\le\frac1{2\sqrt{d(R+5/4)}\sqrt{2\log(8R)}},\qquad
 \sigma_2\le\sqrt{\frac{21}{14848R}},\qquad
 \sigma_3\le\frac{\sqrt{\beta_0}}2,
 \label{eq:sep-block-floor}
\end{equation}
a finite three-innovation ladder represents $f_*$ exactly at radius $B$, using eight, one and one atoms. The squared errors of the same three full comparator classes are respectively at least
\begin{equation*}
 A^2\left(\frac{\sqrt7}4-\sqrt{\frac{14}{39}}\right)^2,\qquad
 A^2\left(\frac{\sqrt7}4-\sqrt{\frac3{14}}\right)^2,\qquad
 A^2\left(\frac{\sqrt7}4-\sqrt{\frac2{\binom d2}}\right)^2.
\end{equation*}
\end{enumerate}
All six bounds are positive in their stated cases and hold for arbitrary positive comparator bandwidths, with all layers jointly variable. They extend to the $L^2(P_d)$ closures of the comparator classes. The bandwidth conditions are sufficient for the three-innovation constructions. Taking $R=d$ in \eqref{eq:sep-block-floor} gives one resource specification fixed before sampling that covers the entire union $\mathcal U_d(A)$ for $d\ge6$; the weaker pair-specific condition \eqref{eq:sep-floor} remains sufficient for $\cT_d(A)$.
\end{mmgkltheorem}

Gaussian innovations can concentrate energy along the unknown interaction, while the exponential hierarchy distributes it across coordinate subsets. The comparison fixes unit innovation weights and gives the shallow comparator the same total innovation mass three. The extension adds higher-order targets at this budget while retaining the original pair constants. Section~S6 in the Supplementary Material gives the exact pair frontiers and both finite constructions, together with the full comparator lower bounds.

\subsection{Learning the unknown interaction}
\label{subsec:sep-statistical}
Next we study the comparison of these class in terms of prediction accuracy.
We compare the excess risk of an explicit selector with the approximation lower bounds in \Cref{thm:sep-main}, which apply to every output in each comparator class.
Let $n\ge1$ and suppose the observations are iid with
\begin{equation}
 X_i\sim P_d,\qquad Y_i=f_*(X_i)+\xi_i,\qquad
 \E(\xi_i\mid X_i)=0,\quad |\xi_i|\le\nu,\quad f_*\in\mathcal U_d(A).
 \label{eq:sep-observation-model}
\end{equation}
The amplitude $A>0$ is fixed and known, and $\nu\ge0$. For squared population risk $R(f)=\E(Y-f(X))^2$, conditional mean zero gives
\begin{equation*}
 R(f)-R(f_*)=\norm{f-f_*}_{L^2(P_d)}^2,\qquad R(f_*)=\E\xi^2.
\end{equation*}
For a fitted predictor this identity is conditional on the training observations and uses an independent test observation.

\begin{mmgklproposition}[Finite-sample guarantees for interaction selection]
\leavevmode\phantomsection\label{prop:sep-statistical}\ignorespaces
Assume \eqref{eq:sep-observation-model} and set $K=2\binom d2$ and $B=\sqrt2A$.
\begin{enumerate}[label=(\roman*)]
\item If $\nu<A$, there is an explicit selector $\widehat f\in\mathcal U_d(A)$, not given the generating family, for which
\begin{equation*}
 \Prob(\widehat f\ne f_*)\le
 \begin{cases}
 (K-2)2^{-n},&f_*\in\cT_d(A),\\
 K(5/8)^n+2^{d-2}(15/16)^n,&f_*\in\mathcal F_d(A).
 \end{cases}
\end{equation*}
When the target is a pair, the selector returns a sign-consistent pair. The first bound holds for every selector with this property. Identification requires $O(nd^2+d^3)$ bit operations after $n$ response-sign comparisons. For $d\ge6$, write $p_{d,n}=\min\{1,3\cdot2^{d-2}(15/16)^n\}$. The error probability is uniformly at most $p_{d,n}$, and
\begin{equation*}
 \E_{D_n}\{R(\widehat f)-R(f_*)\}\le4A^2p_{d,n}.
\end{equation*}
The sample order $d+\log(1/\delta)$ is sufficient for exact recovery with probability at least $1-\delta$. For $d\ge12$ and $0<\delta\le1/4$, this order is necessary even to guarantee squared error below $A^2/8$ with that probability uniformly over the full variable-size union and the allowed noise laws.
\item For any $\nu\ge0$, let $\mathcal V$ be either $\cT_d(A)$ or $\mathcal U_d(A)$, with $f_*\in\mathcal V$. Any $\eta$-approximate empirical squared-risk minimizer over $\mathcal V$, with $\eta\ge0$, satisfies, with probability at least $1-\delta$ for every $0<\delta<1$,
\begin{equation*}
 R(\widehat f)-R(f_*)\le
 2\eta+\frac{32A^2+26\nu^2}{3n}\log\frac{|\mathcal V|}{\delta}.
\end{equation*}
For $\mathcal V=\cT_d(A)$ this retains $|\mathcal V|=K$ and exact minimization in $O(nd^2)$ arithmetic operations. Union enumeration attains $\eta=0$, with potentially exponential cost in $d$.
\end{enumerate}
Under \eqref{eq:sep-floor}, every pair output is in $\mathscr G_{d,3}(B)$; under \eqref{eq:sep-block-floor} with $R=d$, every union output is in that class. Recovery attains Bayes risk. A risk bound below the corresponding floor in \Cref{thm:sep-main}(i) or (ii) gives a prediction advantage over every member of that comparator class.
\end{mmgklproposition}

The proof is given in Section~%
S6.4%
~of the Supplementary Material. In part~(i), the selector first checks the signed pairs. Only if none agrees with the observed response signs does it use binary linear algebra to recover the blocks from the same sample. Finite-class concentration gives the bound for every stated noise level. The prediction guarantees apply to these explicit selectors, which search over the specified target families.

Section~S6.3 of the Supplementary Material examines when an empirical bandwidth grid permits the pair construction. Section~S6.5 converts the objective value of a feasible fit for $\varepsilon$-insensitive support vector regression (SVR) into a squared-risk bound under the stated complete-design, scaling and noise assumptions. It also gives the objective frontier and a constructive augmentation, and describes the remaining optimization question.

\subsection{A uniform comparison for nonparametric regression}
\label{subsec:continuous-application}
The second application concerns an infinite-dimensional family of regression functions on a continuous input domain. Fix integers $d\ge1$ and $N\ge64$ before sampling, let $Z\in[0,1]^d$, and put $X=x(Z)=(Z,1)/\sqrt{d+1}$. The constant coordinate is available to both methods. Theorem~S7.C in the Supplementary Material constructs an infinite-dimensional family $\mathcal M_{N,d}$ of analytic targets. Each target consists of an unknown signed coordinate profile plus a small RKHS perturbation that may depend on all covariates.

The radius $r_N$ bounds the infimal RKHS norm in the one-innovation GKL class $\cB_2^{\mathrm G}(r_N)$, which contains $\mathcal M_{N,d}$. The budget $B_{N,d}$ bounds Chen's $p=2$ complexity for the ReLU NHL component \citep{chen2024}. The comparator allows every finite depth, arbitrary width, all admissible layer measures, a free output intercept and clipping at $M\ge3$. The constant input coordinate is available throughout, with no additional unpenalized hidden biases. For $\lambda_1=1$ we use
\[
 \underline\sigma_1=\frac{1}{2N\sqrt{d+1}},\qquad
 r_N=\sqrt{\frac{3N}{2}},\qquad
 B_{N,d}=r_N\sqrt{1+32(d+1)N^2}.
\]

Indeed, substituting $L=2$, $\lambda_1=1$ and the bandwidth floor above into \eqref{eq:main-full-complexity} gives
\[
 C_2=\left(1+\frac{8}{\underline\sigma_1^2}\right)^{1/2}
    =\sqrt{1+32(d+1)N^2}.
\]
Since $\|X\|_2\le1$, the direct Gaussian-complexity bound for GKL is $r_N C_2/\sqrt n$ by Theorem \ref{thm:full-adaptive-complexity}. We set the NHL budget equal to its numerator. This choice accounts for the GKL bandwidth while retaining each class's own norm and complexity convention.

Let $P_Z$ be any Borel probability law on $[0,1]^d$ and let $\mathsf U_d$ denote the uniform law. For $m\in\mathcal M_{N,d}$, GKL has zero approximation error. If $P_Z(A)\ge\vartheta\mathsf U_d(A)$ for every Borel set $A$, where $0\le\vartheta\le1$, the squared approximation error of every predictor in the specified ReLU class and its $L^2(P_X)$ closure is at least $\vartheta/5184$. This lower bound is positive for $\vartheta>0$ and permits an arbitrary singular component in the remaining mass.

Suppose $Y=m(X)+\xi$ with $\E(\xi\mid X)=0$ and $|\xi|\le a$ almost surely for fixed $a\ge0$. Set $M=3+a$, $R(g)=\E(Y-g(X))^2$ and $R^*=\E\xi^2$. Since $\|m\|_\infty<3$, clipping at $M$ leaves the target unchanged. For any $P_Z$, i.i.d.\ observations and $0<\delta<1$, \Cref{cor:full-adaptive-generalization}(ii) gives, with probability at least $1-\delta$,
\[
 R(\widehat g)-R^*
 \le \frac{CMB_{N,d}}{\sqrt n}
    +CM^2\sqrt{\frac{\log(4/\delta)}n}+\eta
\]
for every measurable $\eta$-approximate empirical squared-risk minimizer $\widehat g$ over the full GKL radius class clipped at $M$. For fixed $\vartheta>0$, confidence level and $\eta<\vartheta/5184$, the bound falls below the comparator floor for sufficiently large $n$. With $\eta_n=1/n$ and fixed resources, expected excess risk tends to zero uniformly over the target family and all input laws. The positive comparator floor persists for laws with the stated fixed uniform component. Section~S7.3 gives the proof and sample condition. Section~S7.2 gives the sharper floor $1/216$ for its single target and input law.

{
\section{Simulation studies}
\label{sec:simulation-studies}
In this section, we perform simulation studies to demonstrate the advantage of our GKL compared with some other classes. 
The first study examines the pair-interaction model of Section~\ref{sec:sep-comparison}. We compare prediction and pair recovery using finite kernel dictionaries and a separate empirical minimizer over signed pairs. The second study asks whether learning a nonlinear coordinate improves prediction on the unit sphere.

\subsection{Learning sparse interactions}
\label{subsec:sparse-study}
We draw $X$ uniformly from the normalized Boolean cube with $d=8$ and set $Y=\theta S_jS_k+\xi$, with independent $\xi\sim\operatorname{Unif}[-2,2]$. In each replication we draw a new pair $(j,k)$ and sign $\theta$, both unknown to the fitting procedures. For each $n\in\{16,32,64,128\}$ we consider 128 independent replications, with a common radius $J_{d,k}\le\sqrt2$. We calculate prediction error exactly by comparing the predictions with the noiseless target at all 256 cube vertices.

For each possible pair, the construction in Section~S6 in the Supplementary Material supplies a kernel with three unit-mass Gaussian innovations. GKL-3 fits a norm-constrained least-squares head with a free intercept for each of these 28 kernels and selects the smallest training loss. GKL-2 uses the corresponding two-innovation dictionary. The shallow dictionary has total Gaussian mass three. HLZ selects among 16 scale/depth choices using the same constrained fitting rule. Section~S8.5 specifies the menus, population normalization, numerical solver and random streams. Each method fits over its finite menu, using only the training observations to select a predictor. The generating pair and test responses are withheld.

We also report Pair ERM, the exact empirical selector over the 56 signed targets in \Cref{prop:sep-statistical}. The selector performs exhaustive quadratic-feature selection, and its output has a feasible three-innovation GKL realization within the stated radius. Here $\nu=2>A=1$, so part~(ii) of \Cref{prop:sep-statistical} applies to Pair ERM. The sign recovery guarantee in part~(i) requires $\nu<A$. The bound in part~(ii) does not certify the observed ranking at these sample sizes. The kernel methods optimize over their respective finite menus.

\begin{table}[tb]

\centering

\caption{Sparse-interaction prediction error at a common normalized norm budget. Entries are means over 128 replications, with Monte Carlo standard errors in parentheses. GKL-3, GKL-2, shallow and HLZ fit constrained heads over their stated kernel menus. Pair ERM is the separate finite-target selector.}
\label{tab:sparse-interaction-study}
\begin{tabular}{rccccc}
\toprule
$n$ & GKL-3 & GKL-2 & Shallow & HLZ & Pair ERM\\
\midrule
16 & $0.6269\ (0.0608)$ & $0.6571\ (0.0567)$ & $0.7060\ (0.0574)$ & $1.1175\ (0.0149)$ & $0.5938\ (0.0811)$\\
32 & $0.1960\ (0.0244)$ & $0.2313\ (0.0235)$ & $0.2662\ (0.0280)$ & $1.0308\ (0.0122)$ & $0.0156\ (0.0156)$\\
64 & $0.0812\ (0.0045)$ & $0.1040\ (0.0046)$ & $0.1136\ (0.0045)$ & $0.9156\ (0.0051)$ & $0.0000\ (0.0000)$\\
128 & $0.0455\ (0.0024)$ & $0.0604\ (0.0024)$ & $0.0718\ (0.0022)$ & $0.8387\ (0.0031)$ & $0.0000\ (0.0000)$\\
\bottomrule
\end{tabular}
\end{table}

At $n=64$ and $128$, GKL-3, GKL-2, the shallow Gaussian method and Pair ERM recovered the correct signed pair in all 128 replications. Screening by marginal correlations succeeded only four times at each sample size (Table~\ref{tab:sparse-recovery-supp}). Even when the Gaussian methods recovered the same pair and sign, their prediction errors differed. At $n=128$, GKL-3 had the smallest mean prediction error among the kernel menus, $0.0455$, compared with $0.0604$ for GKL-2, $0.0718$ for the shallow mixture and $0.8387$ for HLZ (Table~\ref{tab:sparse-interaction-study}). Pair ERM uses the known unit amplitude and therefore had zero error whenever it recovered the signed pair. The kernel methods also estimate the coefficients of the fitted function.

\begin{table}[tb]

\centering
\caption{Correct signed-pair selections out of 128 replications in the
sparse-interaction study. The marginal-control column also reports its
mean prediction error and Monte Carlo standard error.}
\label{tab:sparse-recovery-supp}
\begin{tabular}{rcccccc}
\toprule
$n$ & GKL-3 & GKL-2 & Shallow & Pair ERM & Marginal & Marginal error\\
\midrule
16  & 92 & 91 & 89 & 90  & 6 & $1.9063\ (0.0375)$\\
32  & 123& 123& 121& 127 & 8 & $1.8750\ (0.0430)$\\
64  & 128& 128& 128& 128 & 4 & $1.9375\ (0.0309)$\\
128 & 128& 128& 128& 128 & 4 & $1.9375\ (0.0309)$\\
\bottomrule
\end{tabular}
\end{table}

\subsection{Prediction with a learned nonlinear coordinate}
\label{sec:shared-coordinate-experiment}

Section~\ref{subsec:continuous-application} and Theorem~S7.C in the Supplementary Material establish a prediction advantage over budgeted ReLU NHLs for an analytic family on a cube. Here we examine whether learning both the direction and the shape of a nonlinear coordinate on a sphere improves prediction relative to three alternatives selected by validation. Section~S8.2 in the Supplementary Material shows that the averaged GKL fit admits an affine depth-three realization and bounds its bandwidths and norm. The comparison of the four fitted procedures is empirical.
Let $X$ be uniform on the unit sphere in $\R^8$, and draw an orthonormal pair
$u,v$ independently in each replication. Write $U=\sqrt8\,u^{\T}X$ and
$V=\sqrt8\,v^{\T}X$, and define
\begin{equation*}
 g_\eta(X)=U+\eta\overline\kappa_{0.7}(V,0.75),
 \qquad
 F_\eta(X) =0.5g_\eta(X) +1.5\overline\kappa_{0.65}(g_\eta(X),0.8).
\end{equation*}
The response is $Y=f_\eta(X)+\xi$, where
$f_\eta=(F_\eta-\mu_\eta)/s_\eta$ and $\xi$ is independent uniform noise
on $[-0.5,0.5]$. The constants $\mu_\eta$ and $s_\eta$ are Monte Carlo estimates of the mean and standard deviation of $F_\eta(X)$ under the stated input law. We compute them once from a sample of 262144 inputs separate from both fitting and evaluation. The resulting population centering and scaling of $f_\eta$ are approximate. Section~S8 lists the values used.

 The primary setting uses $\eta=1$
and $n=128$ observations. The nonlinear coordinate $g_\eta$ is shared by
the linear and Gaussian terms in the response. Setting $\eta=0$ gives
a control with $g_0(X)=U=\sqrt8\,u^\T X$, which is linear in the original input $X$. The outer response $F_0(X) =0.5U+1.5\overline\kappa_{0.65}(U,0.8)$ remains nonlinear in $U$. The control thus isolates the nonlinear deformation of the coordinate.

The fitted GKL has two Gaussian innovations, each of strength $1.5$,
and learns its directions, coefficients, centers and bandwidths.
Validation selects either the fitted parametric predictor or kernel ridge
regression in its learned RKHS. For HLZ we tune the depth, bandwidth and
ridge parameter, allowing both Gaussian and $L^1$-Laplace base kernels.
The other comparisons use a Gaussian kernel with a fitted linear metric
and a neural network with one hidden layer. All methods receive the same
inputs and noisy responses. For each of four fixed $75/25$ splits,
we refit the selected model on all $n$ observations and average the
predictions from the four refits. The resulting affine GKL retains the
two innovation strengths. Section~S8 in the Supplementary Material gives
the complete tuning menus and computational costs.

We fixed the fitting procedure and analysis before generating 64 independent primary replications. In each replication, we estimate prediction error by the mean squared difference from $f_\eta$ at 8192 independent query inputs shared by all methods. Against each alternative, the prespecified criteria require a reduction in mean error of at least $20\%$ and an absolute reduction of at least $0.02$.

Separately, for each comparator and each margin, a one-sided exact binomial test assesses whether the probability of exceeding that margin in a fresh replication is greater than one half. This probability includes variation in the query sample. Ties count as failures. We use a Bonferroni adjustment for the 18 tests across the final study and two earlier development studies at familywise level $0.05$; see Table~S.1 in Section~S8.3 of the Supplementary Material. 

\begin{table}[t]

\centering
\caption{Prediction error for the nonlinear-coordinate model with $n=128$.
Errors are averaged over 64 replications.  The reduction is
$1-\overline R_{\rm GKL}/\overline R_{\rm comparator}$.
The final column gives the larger of the two adjusted $p$-values
for the relative and absolute margins.}
\label{tab:shared-coordinate-primary}
\begin{tabular}{lrrr}
\toprule
Method & Mean error & GKL reduction & Adjusted $p$\\
\midrule
GKL & 0.05572 & --- & ---\\
HLZ & 0.29765 & 81.3\% & $9.76\times10^{-19}$\\
Learned metric & 0.10689 & 47.9\% & $9.05\times10^{-7}$\\
Shallow network & 0.21344 & 73.9\% & $6.34\times10^{-17}$\\
\bottomrule
\end{tabular}
\end{table}

Table~\ref{tab:shared-coordinate-primary} indicates that GKL had the lowest mean prediction error in the primary study. Against the learned metric, mean error fell from $0.10689$ to $0.05572$. GKL exceeded each margin in 53 of the 64 replications and both margins simultaneously in 52 replications. Against HLZ, it exceeded both margins in all 64 replications. Against the shallow network, it exceeded the relative margin in 63 replications and the absolute margin in all 64. All six tests for the final study rejected their null hypotheses after adjustment.

Three secondary comparisons, each based on eight replications, illustrate how the results vary with sample size and the choice of coordinate (Table~\ref{tab:supp-shared-secondary}). With $\eta=1$, the learned metric had lower mean error than GKL at $n=64$ ($0.26150$ versus $0.27433$). At $n=256$, GKL had lower mean error ($0.01334$ versus $0.04784$). When the shared coordinate was linear ($\eta=0$, $n=128$), mean errors were similar, $0.02477$ for GKL and $0.02572$ for the learned metric. The control shares directions, inputs and noise with the first eight primary replications. These smaller comparisons are descriptive.

\begin{table}[tb]

\caption{Mean query prediction error in the three secondary settings.
Each row gives a descriptive summary of eight replications.}
\label{tab:supp-shared-secondary}
\centering
\begin{tabular}{rrrrrr}
\toprule
$n$ & $\eta$ & GKL & HLZ & Metric & Network\\
\midrule
64 & 1 & 0.27433 & 0.33503 & 0.26150 & 0.33962 \\
256 & 1 & 0.01334 & 0.25208 & 0.04784 & 0.14992 \\
128 & 0 & 0.02477 & 0.24899 & 0.02572 & 0.04026 \\
\bottomrule
\end{tabular}
\end{table}

\paragraph*{Code and data availability}
Both simulation studies use synthetic data. The
\href{https://drive.google.com/file/d/1CNMJ7QqImlyMkr4a7Vi0cPHbuf3THMtc/view?usp=sharing}{replication archive}
contains the code, simulation protocols, random seeds, and reproduction
instructions for both studies. For the sparse-interaction study
(Section~\ref{subsec:sparse-study}), it includes the simulated observations,
predictions, and results for each method across all 512 replications.
For the nonlinear-coordinate study
(Section~\ref{sec:shared-coordinate-experiment}), it includes the recorded
prediction errors for all 88 final replications and the code to regenerate
the observations and refit all four methods. Section~S8 in the Supplementary Material
describes the simulation designs and fitting procedures.
}

\section{Discussion}
\label{sec:discussion}\label{sec:conclusion}
The RKHS norm determines which signals a given kernel can represent within a prescribed budget. For GKLs, the full adaptive complexity bound gives control of finite-sample estimation error uniformly over the admissible representations at fixed depth, radius, strengths and positive bandwidth floors. The resulting guarantee applies to empirical minimization over the specified radius class, with an explicit allowance for optimization error. For the squared loss, the bound separates optimization error from approximation and estimation error. For a fixed realized kernel chosen independently of the fitting sample, the expected squared risk of exact ridge regression converges to the best risk in the RKHS closure when $\E Y^2<\infty$, $\rho_n\to0$ and $n\rho_n\to\infty$. The normalized interaction comparison gives a concrete setting in which additional Gaussian innovations reduce representation cost, and the explicit selector learns the relevant interaction.

For the infinite-dimensional analytic family in the nonparametric comparison, approximate empirical minimization over the clipped GKL class gives uniform consistency under the stated budget and optimization tolerance. For input laws with a fixed positive uniform component on the cube, every predictor in the specified ReLU NHL class has a positive approximation floor.

The sparse-interaction study links finite kernel selection to the representation budgets of the theoretical example and reports both pair recovery and prediction. The fitted predictors come from a search over prespecified finite menus.

The nonlinear-coordinate experiment evaluates a finite fitted procedure in a complementary model. In the primary study with 128 observations, its mean prediction error is lower than that of the learned Gaussian metric, exponential hierarchy and shallow network. The linear-coordinate control produces similar errors for GKL and the learned metric, and the smaller $n=64$ study favors the metric. Together these results describe when learning a nonlinear coordinate helped prediction in the study.

The supporting analysis gives covariance refinements and approximations with finitely many supports and truncated Gaussian profiles that retain the lower-level functions exactly. It also controls the effect of uniform kernel approximation on ridge risk and gives a consistent finite-profile construction for frozen supports. A separate construction in Section~S9 approximates the target with finite networks at every layer. Further statistical and computational questions concern localized learning bounds and guarantees for the optimization and validation procedures used to select learned representations.

\paragraph*{Statement on AI use}
Generative AI tools assisted with manuscript editing, LaTeX formatting, literature searches and comparisons, exploration of potential counterexamples, experimental design, and code implementation. The authors reviewed the AI-assisted material and take full responsibility for the final manuscript.

\bibliographystyle{plainnat}
\bibliography{references}

\begin{thebibliography}{34}
\providecommand{\natexlab}[1]{#1}
\providecommand{\url}[1]{\texttt{#1}}
\expandafter\ifx\csname urlstyle\endcsname\relax
  \providecommand{\doi}[1]{doi: #1}\else
  \providecommand{\doi}{doi: \begingroup \urlstyle{rm}\Url}\fi

\bibitem[Aronszajn(1950)]{aronszajn1950}
Nachman Aronszajn.
\newblock Theory of reproducing kernels.
\newblock \emph{Transactions of the American Mathematical Society}, 68\penalty0
  (3):\penalty0 337--404, 1950.
\newblock \doi{10.1090/S0002-9947-1950-0051437-7}.

\bibitem[Bartlett and Mendelson(2002)]{bartlett2002}
Peter~L. Bartlett and Shahar Mendelson.
\newblock {Rademacher} and {Gaussian} complexities: Risk bounds and structural
  results.
\newblock \emph{Journal of Machine Learning Research}, 3:\penalty0 463--482,
  2002.

\bibitem[Bartolucci et~al.(2023)Bartolucci, De~Vito, Rosasco, and
  Vigogna]{bartolucci2023rkbs}
Francesca Bartolucci, Ernesto De~Vito, Lorenzo Rosasco, and Stefano Vigogna.
\newblock Understanding neural networks with reproducing kernel {Banach}
  spaces.
\newblock \emph{Applied and Computational Harmonic Analysis}, 62:\penalty0
  194--236, 2023.
\newblock \doi{10.1016/j.acha.2022.08.006}.
\newblock URL
  \url{https://www.sciencedirect.com/science/article/pii/S1063520322000768}.

\bibitem[Bartolucci et~al.(2024)Bartolucci, De~Vito, Rosasco, and
  Vigogna]{bartolucci2024deeprkbs}
Francesca Bartolucci, Ernesto De~Vito, Lorenzo Rosasco, and Stefano Vigogna.
\newblock Neural reproducing kernel {Banach} spaces and representer theorems
  for deep networks, 2024.
\newblock URL \url{https://arxiv.org/abs/2403.08750}.

\bibitem[Berlinet and Thomas-Agnan(2004)]{berlinet2004}
Alain Berlinet and Christine Thomas-Agnan.
\newblock \emph{Reproducing Kernel {Hilbert} Spaces in Probability and
  Statistics}.
\newblock Kluwer Academic Publishers, 2004.

\bibitem[Bohn et~al.(2019)Bohn, Griebel, and Rieger]{bohn2019representer}
Bastian Bohn, Michael Griebel, and Christian Rieger.
\newblock A representer theorem for deep kernel learning.
\newblock \emph{Journal of Machine Learning Research}, 20\penalty0
  (64):\penalty0 1--32, 2019.
\newblock URL \url{https://jmlr.org/papers/v20/17-621.html}.

\bibitem[Chamakh et~al.(2020)Chamakh, Gobet, and Szab{\'o}]{chamakh2020orlicz}
Linda Chamakh, Emmanuel Gobet, and Zolt{\'a}n Szab{\'o}.
\newblock Orlicz random fourier features.
\newblock \emph{Journal of Machine Learning Research}, 21\penalty0
  (145):\penalty0 1--37, 2020.
\newblock URL \url{https://www.jmlr.org/papers/v21/19-1031.html}.

\bibitem[Chandrasekaran and Jordan(2013)]{chandrasekaran2013}
Venkat Chandrasekaran and Michael~I Jordan.
\newblock Computational and statistical tradeoffs via convex relaxation.
\newblock \emph{Proceedings of the National Academy of Sciences}, 110\penalty0
  (13):\penalty0 E1181--E1190, 2013.

\bibitem[Chen(2024)]{chen2024}
Zhengdao Chen.
\newblock Neural {Hilbert} ladders: Multi-layer neural networks in function
  space.
\newblock \emph{Journal of Machine Learning Research}, 25\penalty0
  (109):\penalty0 1--65, 2024.

\bibitem[Cortes et~al.(2010)Cortes, Mohri, and
  Rostamizadeh]{cortes2010generalizationboundslearning}
Corinna Cortes, Mehryar Mohri, and Afshin Rostamizadeh.
\newblock Generalization bounds for learning kernels.
\newblock In \emph{Proceedings of the 27th International Conference on Machine
  Learning}, pages 247--254. Omnipress, 2010.
\newblock URL \url{https://cs.nyu.edu/~mohri/pub/lk.pdf}.

\bibitem[Dette and Zhigljavsky(2021)]{dette2021}
Holger Dette and Anatoly~A. Zhigljavsky.
\newblock Reproducing kernel {Hilbert} spaces, polynomials, and the classical
  moment problem.
\newblock \emph{SIAM/ASA Journal on Uncertainty Quantification}, 9\penalty0
  (4):\penalty0 1589--1614, 2021.
\newblock \doi{10.1137/21M1394965}.

\bibitem[E and Wojtowytsch(2020)]{e2020multilayerbanach}
Weinan E and Stephan Wojtowytsch.
\newblock On the {Banach} spaces associated with multi-layer {ReLU} networks:
  Function representation, approximation theory and gradient descent dynamics.
\newblock \emph{CSIAM Transactions on Applied Mathematics}, 1\penalty0
  (3):\penalty0 387--440, 2020.
\newblock \doi{10.4208/csiam-am.20-211}.
\newblock URL \url{https://www.global-sci.com/csiam-am/article/view/7755}.

\bibitem[Follain and Bach(2025)]{follain2025enhanced}
Bertille Follain and Francis Bach.
\newblock Enhanced feature learning via regularisation: Integrating neural
  networks and kernel methods.
\newblock \emph{Journal of Machine Learning Research}, 26\penalty0
  (172):\penalty0 1--56, 2025.
\newblock URL \url{https://jmlr.org/papers/v26/24-1178.html}.

\bibitem[G{\"o}nen and Alpayd{\i}n(2011)]{gonen2011multiplekernellearning}
Mehmet G{\"o}nen and Ethem Alpayd{\i}n.
\newblock Multiple kernel learning algorithms.
\newblock \emph{Journal of Machine Learning Research}, 12\penalty0
  (64):\penalty0 2211--2268, 2011.
\newblock URL \url{https://jmlr.org/papers/v12/gonen11a.html}.

\bibitem[Heeringa et~al.(2025)Heeringa, Spek, and Brune]{heeringa2025}
Tjeerd~Jan Heeringa, Len Spek, and Christoph Brune.
\newblock Deep networks are reproducing kernel chains, 2025.
\newblock arXiv:2501.03697.

\bibitem[Huang et~al.(2023)Huang, Lu, and Zhang]{huang2023}
Wentao Huang, Houbao Lu, and Haizhang Zhang.
\newblock Hierarchical kernels in deep kernel learning.
\newblock \emph{Journal of Machine Learning Research}, 24\penalty0
  (391):\penalty0 1--30, 2023.

\bibitem[Ji and Fu(2024)]{ji2024finitekernels}
Chunlin Ji and Yuhao Fu.
\newblock Deep kernel regression with finite learnable kernels.
\newblock In \emph{Proceedings of the 15th Asian Conference on Machine
  Learning}, volume 222 of \emph{Proceedings of Machine Learning Research},
  pages 550--565. PMLR, 2024.
\newblock URL \url{https://proceedings.mlr.press/v222/ji24b.html}.

\bibitem[Lanckriet et~al.(2004)Lanckriet, Cristianini, Bartlett, El~Ghaoui, and
  Jordan]{lanckriet2004learningkernelmatrix}
Gert R.~G. Lanckriet, Nello Cristianini, Peter Bartlett, Laurent El~Ghaoui, and
  Michael~I. Jordan.
\newblock Learning the kernel matrix with semidefinite programming.
\newblock \emph{Journal of Machine Learning Research}, 5:\penalty0 27--72,
  2004.
\newblock URL \url{https://jmlr.org/papers/v5/lanckriet04a.html}.

\bibitem[Micchelli and Pontil(2005)]{micchelli2005learningkernelfunction}
Charles~A. Micchelli and Massimiliano Pontil.
\newblock Learning the kernel function via regularization.
\newblock \emph{Journal of Machine Learning Research}, 6:\penalty0 1099--1125,
  2005.
\newblock URL \url{https://jmlr.org/papers/v6/micchelli05a.html}.

\bibitem[Minh(2010)]{minh2010}
Ha~Quang Minh.
\newblock Some properties of {Gaussian} reproducing kernel {Hilbert} spaces and
  their implications for function approximation and learning theory.
\newblock \emph{Constructive Approximation}, 32\penalty0 (2):\penalty0
  307--338, 2010.
\newblock \doi{10.1007/s00365-009-9080-0}.

\bibitem[Mohammadigohari(2026{\natexlab{a}})]{mohammadigohari2026cove}
Mahdi Mohammadigohari.
\newblock Common covariance geometry and certification for {Brownian} kernel
  ladders, 2026{\natexlab{a}}.
\newblock URL \url{https://arxiv.org/abs/2609.29525}.
\newblock arXiv:2609.29525v1.

\bibitem[Mohammadigohari(2026{\natexlab{b}})]{mohammadigohari2026vbkl}
Mahdi Mohammadigohari.
\newblock Variation {Brownian} kernel ladders, 2026{\natexlab{b}}.
\newblock arXiv:2608.13882.

\bibitem[Mohammadigohari et~al.(2026)Mohammadigohari, Di~Fatta, Nicosia, and
  Pardalos]{mohammadigohari2026bkl}
Mahdi Mohammadigohari, Giuseppe Di~Fatta, Giuseppe Nicosia, and Panos~M.
  Pardalos.
\newblock {Brownian} kernel ladders, 2026.
\newblock Revised preprint; arXiv:2606.15812.

\bibitem[Ong et~al.(2005)Ong, Smola, and
  Williamson]{ong2005learningkernelhyperkernels}
Cheng~Soon Ong, Alexander~J. Smola, and Robert~C. Williamson.
\newblock Learning the kernel with hyperkernels.
\newblock \emph{Journal of Machine Learning Research}, 6:\penalty0 1043--1071,
  2005.
\newblock URL \url{https://jmlr.org/papers/v6/ong05a.html}.

\bibitem[Rakotomamonjy et~al.(2008)Rakotomamonjy, Bach, Canu, and
  Grandvalet]{rakotomamonjy2008simplemkl}
Alain Rakotomamonjy, Francis~R. Bach, St{\'e}phane Canu, and Yves Grandvalet.
\newblock {SimpleMKL}.
\newblock \emph{Journal of Machine Learning Research}, 9:\penalty0 2491--2521,
  2008.
\newblock URL \url{https://jmlr.org/papers/v9/rakotomamonjy08a.html}.

\bibitem[Sonnenburg et~al.(2006)Sonnenburg, R{\"a}tsch, Sch{\"a}fer, and
  Sch{\"o}lkopf]{sonnenburg2006largescalemultiple}
S{\"o}ren Sonnenburg, Gunnar R{\"a}tsch, Christin Sch{\"a}fer, and Bernhard
  Sch{\"o}lkopf.
\newblock Large scale multiple kernel learning.
\newblock \emph{Journal of Machine Learning Research}, 7:\penalty0 1531--1565,
  2006.
\newblock URL \url{https://jmlr.org/papers/v7/sonnenburg06a.html}.

\bibitem[Srebro and Ben-David(2006)]{srebro2006learningboundssupport}
Nathan Srebro and Shai Ben-David.
\newblock Learning bounds for support vector machines with learned kernels.
\newblock In \emph{Learning Theory: 19th Annual Conference on Learning Theory},
  volume 4005 of \emph{Lecture Notes in Computer Science}, pages 169--183.
  Springer, 2006.
\newblock \doi{10.1007/11776420_15}.
\newblock URL \url{https://link.springer.com/chapter/10.1007/11776420_15}.

\bibitem[Steinwart and Christmann(2008)]{steinwart2008}
Ingo Steinwart and Andreas Christmann.
\newblock \emph{Support Vector Machines}.
\newblock Springer, 2008.

\bibitem[Steinwart et~al.(2006)Steinwart, Hush, and Scovel]{steinwart2006}
Ingo Steinwart, Don Hush, and Clint Scovel.
\newblock An explicit description of the reproducing kernel {Hilbert} spaces of
  {Gaussian} {RBF} kernels.
\newblock \emph{IEEE Transactions on Information Theory}, 52\penalty0
  (10):\penalty0 4635--4643, 2006.
\newblock \doi{10.1109/TIT.2006.881713}.

\bibitem[Steinwart et~al.(2016)Steinwart, Thomann, and
  Schmid]{steinwart2016hierarchical}
Ingo Steinwart, Philipp Thomann, and Nico Schmid.
\newblock Learning with hierarchical {Gaussian} kernels, 2016.
\newblock arXiv:1612.00824.

\bibitem[Szab{\'o} et~al.(2016)Szab{\'o}, Sriperumbudur, P{\'o}czos, and
  Gretton]{szabo2016distribution}
Zolt{\'a}n Szab{\'o}, Bharath~K. Sriperumbudur, Barnab{\'a}s P{\'o}czos, and
  Arthur Gretton.
\newblock Learning theory for distribution regression.
\newblock \emph{Journal of Machine Learning Research}, 17\penalty0
  (152):\penalty0 1--40, 2016.
\newblock URL \url{https://www.jmlr.org/papers/v17/14-510.html}.

\bibitem[Wahba(1990)]{wahba1990spline}
Grace Wahba.
\newblock \emph{Spline Models for Observational Data}.
\newblock Society for Industrial and Applied Mathematics, 1990.

\bibitem[Wilson et~al.(2016)Wilson, Hu, Salakhutdinov, and Xing]{wilson2016}
Andrew~Gordon Wilson, Zhiting Hu, Ruslan Salakhutdinov, and Eric~P. Xing.
\newblock Deep kernel learning.
\newblock In \emph{Proceedings of the 19th International Conference on
  Artificial Intelligence and Statistics}, volume~51 of \emph{Proceedings of
  Machine Learning Research}, pages 370--378. PMLR, 2016.

\bibitem[Zhang and Zhang(2023)]{zhang2023dklbounds}
Yifan Zhang and Min-Ling Zhang.
\newblock Nearly-tight bounds for deep kernel learning.
\newblock In \emph{Proceedings of the 40th International Conference on Machine
  Learning}, volume 202 of \emph{Proceedings of Machine Learning Research},
  pages 41861--41879. PMLR, 2023.
\newblock URL \url{https://proceedings.mlr.press/v202/zhang23ax.html}.

\end{thebibliography}
\end{document}